\documentclass[conference]{IEEEtran}
\usepackage{amsmath,amssymb}
\usepackage{graphicx}
\usepackage{booktabs}
\usepackage{cite}
\usepackage{url}
\usepackage{textcomp}
\usepackage{hyperref}
\graphicspath{{figures/}}
\begin{document}

\title{Scaling Parallel Spiking Language Models on WikiText-2: Benchmarking StateLeaky and Two Higher-Order Extensions}

% \author{\IEEEauthorblockN{Glenn Grant Richards, Aidan Pinero, and Jose Antonio Alvarez}
% \IEEEauthorblockA{ECE 210: Brain-Inspired Machine Learning\\
% University of California, Santa Cruz\\
% Code and results: \url{https://github.com/arpinero/ECE210-Project}}}

% \author{%
% \IEEEauthorblockN{Glenn Grant Richards}
% \IEEEauthorblockA{UC Santa Cruz\\
% \texttt{ggrantri@ucsc.edu}}
% \and
% \IEEEauthorblockN{Aidan Pinero}
% \IEEEauthorblockA{UC Santa Cruz\\
% \texttt{apinero@ucsc.edu}}
% \and
% \IEEEauthorblockN{Jose Antonio Alvarez}
% \IEEEauthorblockA{UC Santa Cruz\\
% \texttt{jalva182@ucsc.edu}}
% }

\author{%
\begin{tabular}{ccc}
\textbf{Glenn Grant Richards} & \textbf{Aidan Pinero} & \textbf{Jose Antonio Alvarez} \\
UC Santa Cruz & UC Santa Cruz & UC Santa Cruz \\
\texttt{ggrantri@ucsc.edu} & \texttt{apinero@ucsc.edu} & \texttt{jalva182@ucsc.edu} \\[0.75em]
\multicolumn{3}{c}{Code and results: \url{https://github.com/arpinero/ECE210-Project}}
\end{tabular}%
}

\maketitle

\begin{abstract}
Spiking neural networks (SNNs) promise sparse, event-driven computation, but training them on language has been limited by sequential backpropagation through time. StateLeaky, a reset-free leaky integrate-and-fire layer that trains as a parallel convolution, removes this bottleneck. We benchmark it on WikiText-2 against parameter-matched Transformer and GRU baselines, and we add two parallelizable extensions: ComplexStateLeaky, which uses oscillatory complex eigenvalues, and SecondOrderStateLeaky, which cascades two leaky filters and reads out both states. A grid of 109 runs covers three model sizes (1.9M to 17.5M parameters), five context lengths (128 to 2048), and two ablations under an identical 40M-token budget. At the small scale, StateLeaky trails the GRU by 49 test perplexity points and the Transformer by about 2 points at context 512, but it degrades by 7\% from context 128 to 2048 while the Transformer degrades by 50\%. Neither extension improved on StateLeaky. The dual-state readout was the best second-order design, and zero-frequency initialization restored StateLeaky-level quality for the complex model. Estimated energy per token is 13\% to 18\% below the Transformer, mostly because the sequence mixer is cheaper, not because of spike sparsity. Models were still improving when the budget ended, so all findings are fixed-budget comparisons rather than converged results.
\end{abstract}


\section{Introduction}
Spiking neural networks replace dense multiply-accumulate operations with sparse, event-driven accumulations, which makes them attractive for low-power hardware \cite{maass1997,eshraghian2023}. Scaling them to language modeling has been difficult for two reasons. Binary spike activations compress hidden representations, and the leaky integrate-and-fire (LIF) neuron couples a threshold nonlinearity back into its own state, so training requires step-by-step backpropagation through time whose cost grows linearly with sequence length \cite{eshraghian2023,neftci2019}. Dense Transformers avoid the sequential bottleneck through attention \cite{vaswani2017}, which leaves a wide quality gap between spiking and dense language models.

Smith et al.\ recently introduced StateLeaky, which removes the post-spike reset during training so that the membrane update becomes a linear time-invariant recurrence that can be evaluated in parallel as a grouped one-dimensional convolution \cite{smith2026}. They validated it on the synthetic TinyStories corpus \cite{eldan2023}. Two questions remain open. First, how does StateLeaky behave on encyclopedic text such as WikiText-2 \cite{merity2017} relative to parameter-matched dense models, and does the gap narrow as models grow? Second, can the temporal dynamics of StateLeaky be enriched beyond monotonic exponential decay without giving up parallel training?

We address both questions with a controlled benchmark and two extensions. Our contributions are as follows. We implement StateLeaky, ComplexStateLeaky, and SecondOrderStateLeaky as FFT-based causal convolutions in PyTorch and verify them against sequential recurrences. We compare them with Transformer and GRU baselines matched in parameters and training tokens across three model sizes and five context lengths. We report firing rate, an operation-count energy estimate, throughput, and memory alongside perplexity. Finally, we run two ablations, one on the frequency initialization of the complex model and one on the readout of the second-order model. We state three hypotheses at the outset: that the perplexity gap to dense models narrows with scale (H1), that oscillatory dynamics preserve quality at long context (H2), and that second-order filtering with a dual-state readout improves on first-order decay (H3). Our results do not support H1 or H2 and support H3 only in part, and we describe the evidence for each.

\section{Background and Related Work}
Structured state space models \cite{gu2022}, linear recurrent units \cite{orvieto2023}, and selective state spaces \cite{gu2024} train linear recurrences in parallel through convolutions or prefix scans, and they motivate the spiking variants studied here. In the spiking literature, parallel spiking neurons and parallel spiking units use dense transition structures over time \cite{fang2024,li2024}, P-SpikeSSM studies probabilistic spiking state space models \cite{bal2025}, and SpikingSSMs target long-range benchmarks with sparse parallel layers \cite{shen2025}. SpikeGPT is the closest published spiking language model, but it uses 216M parameters with pre-training \cite{zhu2024}, so the regime of small models trained from scratch is largely unmapped. StateLeaky \cite{smith2026} sits in this family as a first-generation model with diagonal, time-invariant decay.

Two biological observations motivate our extensions. Real exponential decay limits a linear recurrence to monotonic memory, whereas complex eigenvalues provide oscillatory basis functions \cite{gu2022,orvieto2023}. Cortical neurons also show subthreshold resonance and second-order synaptic kinetics, in which a finite synaptic rise time precedes somatic decay \cite{gerstner2014}.

\section{Methods}
\subsection{StateLeaky}
A LIF layer with $C$ channels receives a synaptic current $\mathbf{I}_t=W\mathbf{x}_t$ and updates its membrane potential as $\mathbf{v}_t=\boldsymbol{\beta}\odot\mathbf{v}_{t-1}+\mathbf{I}_t-\mathbf{s}_{t-1}\theta$ with $\mathbf{s}_t=H(\mathbf{v}_t-\theta)$, where $\boldsymbol{\beta}\in(0,1)^C$ is a learned per-channel decay and $\theta$ is the firing threshold. The reset term prevents parallel evaluation. Following \cite{smith2026}, we drop it during training, so $\tilde{\mathbf{v}}_t=\boldsymbol{\beta}\odot\tilde{\mathbf{v}}_{t-1}+\mathbf{I}_t$ unrolls into a causal convolution with kernel $h_k=\beta^k$ for $k=0,\dots,T-1$. We evaluate it by FFT with zero padding to at least $2T-1$ samples, which costs $O(TC\log T)$ per layer in training and $O(C)$ per token in recurrent form. Gradients pass through the threshold with the fast-sigmoid surrogate $\partial s/\partial \tilde v=(1+k|\tilde v-\theta|)^{-2}$ \cite{neftci2019}, and we use $\theta=1$ and $k=25$.

\subsection{ComplexStateLeaky}
\begin{figure}[t]
\centering
\includegraphics[width=\columnwidth]{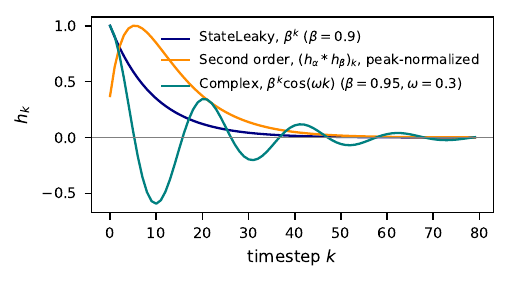}
\caption{Impulse-response kernels of the three spiking mixers. StateLeaky decays monotonically, the second-order kernel rises to a delayed peak, and the complex kernel oscillates.}
\label{fig:kernels}
\end{figure}

We replace the real decay with a complex eigenvalue $\lambda_c=\beta_c e^{i\omega_c}$ per channel, where $\omega_c$ is a learned angular frequency. Because the input current is real and the recurrence is linear, the real part of the state is a convolution with the damped cosine
\begin{equation}
h^{\mathrm{cx}}_k=\mathrm{Re}(\lambda_c^k)=\beta_c^k\cos(\omega_c k).
\end{equation}
The layer adds $C$ frequency parameters and no sequential cost. The intent is that a token whose trace has decayed below threshold can return at a later phase and trigger a delayed spike (Fig.~\ref{fig:kernels}).

\subsection{SecondOrderStateLeaky}
We apply the leaky update twice in cascade, $\mathbf{u}_t=\boldsymbol{\alpha}\odot\mathbf{u}_{t-1}+\mathbf{I}_t$ and $\tilde{\mathbf{v}}_t=\boldsymbol{\beta}\odot\tilde{\mathbf{v}}_{t-1}+\mathbf{u}_t$. By associativity this is a single convolution with the kernel
\begin{equation}
h^{(2)}_k=\sum_{m=0}^{k}\alpha_c^m\beta_c^{k-m}=\frac{\alpha_c^{k+1}-\beta_c^{k+1}}{\alpha_c-\beta_c},
\end{equation}
which equals $(k+1)\beta_c^k$ when $\alpha_c=\beta_c$. Unlike $h_k=\beta^k$, it has a finite rise time and peaks at a positive delay. We compare three readouts. In the \emph{dual} readout both $\mathbf{u}_t$ and $\tilde{\mathbf{v}}_t$ are thresholded and concatenated into a $2C$-dimensional spike vector before the output projection. In the \emph{single} readout only $\tilde{\mathbf{v}}_t$ is thresholded. In the \emph{cascade} readout $\mathbf{u}_t$ is thresholded first and its spikes drive the second filter.

\subsection{Model Scaffold and Parameter Matching}
All five models share one Pre-LayerNorm residual scaffold. Each block applies a sequence mixer and then a two-layer GELU feed-forward network, each with a residual connection and dropout. The mixer is causal multi-head attention for the Transformer, a single-layer GRU for the recurrent baseline, and a linear input projection, the parallel spiking state, a threshold, and an output projection $W_{\mathrm{mix}}\in\mathbb{R}^{C\times nC}$ for the spiking models, with $n=2$ only for the dual readout. Embeddings are tied to the output head, and only the Transformer has learned positional embeddings. Because the parameter count is linear in the feed-forward width, we solve for the width that matches each model to a Transformer with a $4C$ feed-forward network. The largest deviation across all 109 runs is 0.027\%.

Per-channel decays are parameterized through a sigmoid and initialized with time constants spaced logarithmically from 2 steps to $\min(T,512)$ steps. In the complex model, frequencies are initialized with periods spaced logarithmically from 2 steps to the same upper limit (``log''), uniformly in $[0,\pi]$ (``uniform''), or at zero (``zero''), which makes the kernel equal to StateLeaky at initialization while $\omega$ remains trainable. In the second-order model, $\alpha$ is initialized with time constants from 1.5 to 16 steps.

\section{Experimental Setup}
\subsection{Data and Training}
We use WikiText-2 (raw) \cite{merity2017} with a byte-level BPE tokenizer of 8192 tokens trained on the training split and shared by all models. Every run uses AdamW with peak learning rate $10^{-3}$, moment coefficients $(0.9,0.95)$, weight decay 0.01, dropout 0.1, gradient clipping at 1.0, a 5\% linear warmup, and cosine decay to 10\% of the peak. Each update processes 32{,}768 tokens (so the batch holds $32768/T$ sequences), and every run takes 1{,}220 updates, or 39{,}976{,}960 tokens. Matmuls run in bfloat16, while the FFT convolutions and the GRU run in float32. We evaluate every 100 updates, keep the best validation checkpoint, and allow early stopping with a patience of four evaluations, which never triggered. Experiments ran on two NVIDIA GB300 GPUs with PyTorch 2.10.0, with three concurrent jobs per GPU.

\subsection{Experiment Grid}
The grid has 109 completed runs. The model-scale sweep uses Tiny ($L{=}4$, $C{=}128$), Small ($L{=}6$, $C{=}256$), and Medium ($L{=}8$, $C{=}384$) at $T=512$. The context sweep uses the Small model at $T\in\{128,256,512,1024,2048\}$. The ablations use the Small model at $T\in\{512,1024\}$. Small configurations use three seeds and report the mean and sample standard deviation. Tiny and Medium configurations use one seed, so their trends are descriptive. Total parameter counts are 1.91M, 6.97M, and 17.54M, including the tied embedding.

\subsection{Metrics}
\emph{Perplexity.} Test perplexity is the exponential of the mean token negative log-likelihood over non-overlapping windows of length $T$, with the last partial window dropped. Each window starts without context, so changing $T$ also changes which target tokens are scored and how much history each target sees. We discuss this confound in Section~\ref{sec:discussion}.

\emph{Sparsity and energy.} The firing rate $r$ is the fraction of active spikes over all spiking layers, channels, and positions on the test set, and the sparsity is $S=1-r$. We estimate energy per token by operation counting, $E=E_{\mathrm{AC}}N_{\mathrm{AC}}+E_{\mathrm{MAC}}N_{\mathrm{MAC}}$ with $E_{\mathrm{AC}}=0.9$~pJ and $E_{\mathrm{MAC}}=4.6$~pJ \cite{horowitz2014}, following the convention of \cite{zhu2024,yao2023}. Only the output projection that consumes spikes counts as accumulates, scaled by $r$. All other operations, including the input projection, feed-forward layers, state updates, attention, and the tied output head, count as multiply-accumulates.

\emph{Systems.} We record training throughput as sampled tokens divided by run wall time, and peak GPU memory. Because three jobs shared each GPU, these numbers describe concurrent execution and not isolated kernels.

\section{Results}
\subsection{Model Scale}
\begin{figure}[t]
\centering
\includegraphics[width=\columnwidth]{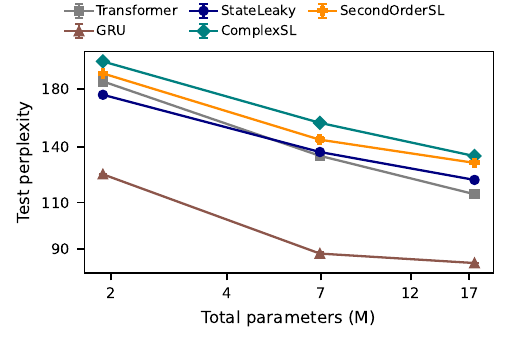}
\caption{Test perplexity versus total parameters at $T=512$. Error bars show one standard deviation where three seeds exist.}
\label{fig:scaling}
\end{figure}

Table~\ref{tab:scale} and Fig.~\ref{fig:scaling} show test perplexity at $T=512$. The GRU is best at every size. StateLeaky beats the Transformer at the Tiny scale (175.8 versus 186.3), trails it slightly at Small (137.1 versus 134.8), and trails it by 7.3 points at Medium (121.4 versus 114.1). The fitted log-log slopes over three sizes are $-0.223$ for the Transformer, $-0.180$ for the GRU, $-0.168$ for StateLeaky, $-0.187$ for ComplexStateLeaky, and $-0.178$ for SecondOrderStateLeaky. The Transformer therefore improves fastest with scale: StateLeaky leads it at Tiny and trails it by a growing margin at Small and Medium. The absolute gap to the GRU shrinks from 51.3 to 36.8 points, but the ratio is non-monotonic (1.41, 1.55, 1.44). Given single seeds at two of the three sizes, we do not find support for H1.

\begin{table}[t]
\centering
\caption{Test perplexity at $T=512$ (mean $\pm$ std over three seeds for Small; single seed otherwise).}
\label{tab:scale}
\small
\setlength{\tabcolsep}{4pt}
\begin{tabular}{lccc}
\toprule
Model & Tiny & Small & Medium\\
\midrule
Parameters & 1.91M & 6.97M & 17.54M\\
\midrule
Transformer & 186.29 & 134.83 $\pm$ 1.36 & 114.11\\
GRU & 124.43 & 88.17 $\pm$ 0.61 & 84.62\\
StateLeaky & 175.76 & 137.07 $\pm$ 0.85 & 121.43\\
ComplexSL (log) & 203.15 & 155.59 $\pm$ 0.57 & 134.66\\
SecondOrderSL (dual) & 192.86 & 144.61 $\pm$ 1.58 & 130.75\\
\bottomrule
\end{tabular}
\end{table}

\subsection{Context Length}
\begin{figure}[t]
\centering
\includegraphics[width=\columnwidth]{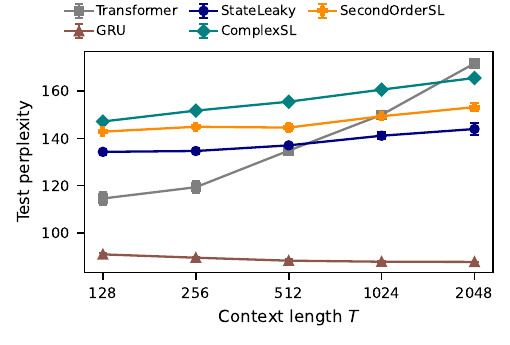}
\caption{Test perplexity of the Small models versus context length, mean over three seeds with one standard deviation. ComplexSL and SecondOrderSL abbreviate the two extensions.}
\label{fig:context}
\end{figure}

Fig.~\ref{fig:context} shows the Small model from $T=128$ to $T=2048$. The GRU improves slightly (90.9 to 87.7). StateLeaky rises from 134.3 to 144.0, a 7\% increase. The Transformer rises from 114.5 to 171.8, a 50\% increase, so StateLeaky is better than the Transformer from $T=1024$ onward (141.2 versus 150.0, then 144.0 versus 171.8). The oscillatory model rises from 147.2 to 165.7, which is about twice the degradation of StateLeaky, and the second-order model rises from 142.9 to 153.3. H2 is therefore not supported: the log-initialized complex model loses more, not less, at long context. The Transformer trend should not be read as proof that longer context hurts attention, because the evaluation protocol changes the scored targets with $T$ (Section~\ref{sec:discussion}).

\subsection{Quality, Sparsity, Energy, and Systems Cost}
Table~\ref{tab:quality} summarizes the Small models at $T=512$. The spiking models fire on 37\% to 40\% of unit-timesteps. Their estimated energy per token is 13.4\% (StateLeaky), 13.3\% (ComplexStateLeaky), and 18.2\% (SecondOrderStateLeaky) below the Transformer, and the GRU is 8.6\% below it. These estimates deserve care. Accumulates account for under 1\% of the estimated energy of the spiking models, and the tied output head alone costs about 9.7~$\mu$J of the roughly 30~$\mu$J total. The reduction relative to the Transformer therefore comes almost entirely from replacing attention with a linear recurrence, not from spike sparsity, and the estimate ignores memory traffic.

\begin{figure}[t]
\centering
\includegraphics[width=\columnwidth]{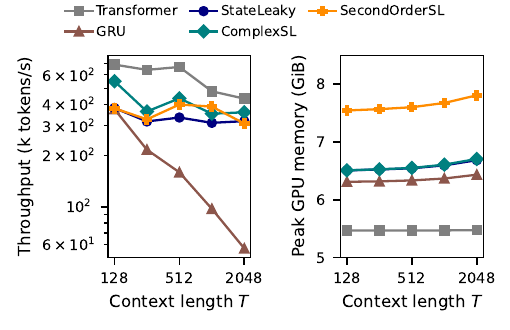}
\caption{Training throughput (left) and peak GPU memory (right) of the Small models. Three jobs shared each GPU, so values reflect concurrent execution.}
\label{fig:systems}
\end{figure}

Fig.~\ref{fig:systems} shows the systems profile. The GRU's throughput falls from 376k to 57k tokens per second between $T=128$ and $T=2048$, a 6.6-fold drop, because it must process time sequentially. StateLeaky and SecondOrderStateLeaky drop by 16\% to 19\%, the complex model by 34\%, and the Transformer by 37\%. At $T=2048$ the spiking models process 309k to 360k tokens per second, 5.5 to 6.4 times the GRU's rate, and they reach 71\% to 83\% of the Transformer's rate. Peak memory is nearly flat in $T$ because the token count per update is fixed, and it is dominated by the output logits. The spiking models use 1.1 to 2.1~GiB more than the Transformer at $T=512$. The ordering within the spiking family is not reliable: StateLeaky has fewer state operations than the complex model yet measures slower, which we attribute to scheduling noise from sharing a GPU but did not isolate.

\begin{table}[t]
\centering
\caption{Small models at $T=512$: quality, sparsity, estimated energy, and concurrent-run cost.}
\label{tab:quality}
\small
\setlength{\tabcolsep}{2.6pt}
\begin{tabular}{lccccc}
\toprule
Model & Test PPL & $r$ & $E$ ($\mu$J/tok) & k tok/s & GiB\\
\midrule
Transformer & 134.83 & -- & 35.0 & 666 & 5.5\\
GRU & 88.17 & -- & 31.9 & 159 & 6.3\\
StateLeaky & 137.07 & 0.404 & 30.3 & 335 & 6.5\\
ComplexSL (log) & 155.59 & 0.390 & 30.3 & 435 & 6.6\\
SecondOrderSL (dual) & 144.61 & 0.369 & 28.6 & 400 & 7.6\\
\bottomrule
\end{tabular}
\end{table}

\subsection{Ablations}
\begin{figure}[t]
\centering
\includegraphics[width=\columnwidth]{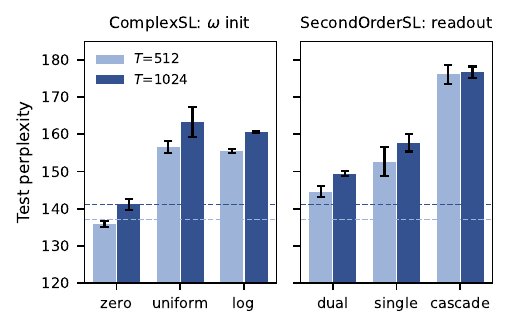}
\caption{Ablations at $T=512$ and $T=1024$ (Small, three seeds). Left: complex-model frequency initialization. Right: second-order readout. Dashed lines mark StateLeaky at the same $T$.}
\label{fig:ablation}
\end{figure}

Fig.~\ref{fig:ablation} and Table~\ref{tab:ablation} report the ablations. For the complex model, zero-frequency initialization lowers test perplexity from 155.59 to 135.97 at $T=512$ and from 160.71 to 141.13 at $T=1024$, and uniform initialization is no better than the log schedule. Zero initialization is statistically indistinguishable from StateLeaky with three seeds (137.07 and 141.16), so we cannot claim that learned frequencies help. We did not record the final $\omega$ values and so cannot say whether oscillation emerged during training. For the second-order model, the dual readout (144.61) beats the single readout (152.68) and the cascade readout (176.20) at $T=512$, and the ordering is the same at $T=1024$. The cascade readout also fires most often (sparsity 0.47 versus 0.63 for dual). A plausible but untested explanation is that thresholding the intermediate state discards subthreshold information before the second filter. Even the best second-order variant remains 7.5 points behind StateLeaky at $T=512$, so H3 is only partly supported: the dual readout is clearly the best second-order design, but second-order filtering did not beat first-order decay.

\begin{table}[t]
\centering
\caption{Ablation test perplexity (Small, three seeds) with sparsity $S$ in parentheses.}
\label{tab:ablation}
\small
\setlength{\tabcolsep}{4pt}
\begin{tabular}{llcc}
\toprule
Model & Variant & $T=512$ & $T=1024$\\
\midrule
StateLeaky & -- & 137.07 & 141.16\\
ComplexSL & zero & 135.97 (0.599) & 141.13 (0.588)\\
ComplexSL & uniform & 156.58 (0.676) & 163.27 (0.675)\\
ComplexSL & log & 155.59 (0.610) & 160.71 (0.607)\\
SecondOrderSL & dual & 144.61 (0.631) & 149.43 (0.627)\\
SecondOrderSL & single & 152.68 (0.557) & 157.68 (0.546)\\
SecondOrderSL & cascade & 176.20 (0.468) & 176.73 (0.475)\\
\bottomrule
\end{tabular}
\end{table}

\section{Discussion and Limitations}
\label{sec:discussion}
\begin{figure}[t]
\centering
\includegraphics[width=\columnwidth]{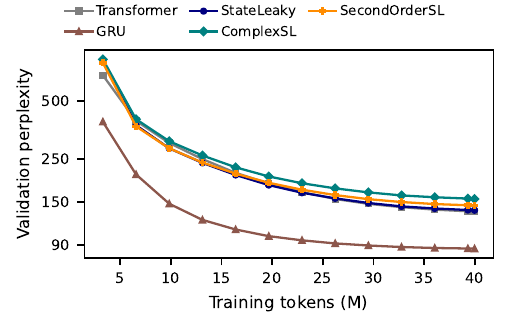}
\caption{Validation perplexity versus training tokens for the Small models at $T=512$ (mean over three seeds). All curves are still falling at the end of the budget.}
\label{fig:curves}
\end{figure}

\emph{Fixed budget, not convergence.} Validation perplexity was still decreasing at the end of every default run (Fig.~\ref{fig:curves}), and the best checkpoint came from the final evaluation in 100 of 109 runs. Our comparisons are therefore at 40M tokens, and the ranking could change with longer training. Notably, the Transformer, which is usually data hungry, may be the most disadvantaged by this budget.

\emph{Evaluation protocol.} We score non-overlapping windows of length $T$, each starting with no context, and drop the last partial window. Changing $T$ changes both the history available to each target and the set of scored targets, so the context trends reflect our protocol and do not establish an effect of context length itself. A fixed set of target positions with sliding-window evaluation would remove this confound. We also did not isolate why the Transformer optimizes more slowly at long windows under a fixed token budget.

\emph{Energy and timing.} The energy numbers are operation-count estimates in a 45~nm model without memory traffic, not measured GPU energy, and they do not establish a hardware saving. Timing was collected with concurrent jobs, so per-run throughput is not an isolated kernel measurement. A separate shortened benchmark of 2, 3, and 4 workers per GPU found that four workers delivered 18.8\% higher aggregate throughput than three, with gains on both GPUs, but this does not describe the full sweep, which used three workers. The comparison is parameter-matched and token-budget-matched, not compute-matched \cite{hoffmann2022}.

\emph{Implementation scope.} We implemented the spiking layers directly in PyTorch with FFT convolutions and not with the snnTorch modules of \cite{smith2026}. Evaluation also uses the reset-free parallel form, so we did not test the iterative spiking dynamics with reset at inference. Tiny and Medium results are single-seed, and the scaling slopes use only three sizes. Finally, we tuned no hyperparameters per model, which may favor models whose defaults happen to suit this budget.

\section{Conclusion}
We benchmarked a parallel spiking language model, StateLeaky, and two parallelizable extensions on WikiText-2 under matched parameters and tokens. StateLeaky is competitive with a parameter-matched Transformer at moderate context, degrades gracefully with context length in our protocol, and trains several times faster than a GRU at long context, but it does not close the quality gap to the GRU. Neither oscillatory nor second-order dynamics improved on first-order decay. The dual readout is the best second-order design, and zero-frequency initialization is the right baseline for the complex model. The clearest next steps are longer training to convergence, a sliding-window evaluation with fixed target positions, logging of the learned frequencies to test whether oscillation emerges, isolated timing runs, and measured hardware energy.

\section*{Acknowledgment}
All experiments ran on two NVIDIA GB300 GPUs on the Hamming Supercomputer provided by the Naval Postgraduate School.

\end{document}